\documentclass[journal]{IEEEtran}
\usepackage{amssymb}
\usepackage{color}
\usepackage[nocompress]{cite}
\usepackage{booktabs}
\usepackage{multirow}
\usepackage{multicol}
\usepackage{amsfonts}
\usepackage{textcomp}
\usepackage{changepage}
\usepackage{algorithm} 
\usepackage{algorithmic}
\usepackage{float}
\usepackage{tabularx}
\usepackage{amsmath,amsfonts}
\usepackage{algorithmic}
\usepackage{algorithm}
\usepackage{array}
\usepackage{textcomp}
\usepackage{stfloats}
\usepackage{url}
\usepackage{verbatim}
\usepackage{graphicx}
\usepackage[caption=false,font=footnotesize]{subfig}
\usepackage[normalem]{ulem}
\usepackage[table]{xcolor}
\usepackage{pgf}

\definecolor{gainblue}{HTML}{6699CC}
\definecolor{gainred}{HTML}{CC7777}
\definecolor{gainheader}{HTML}{E8EFF4}
\definecolor{predok}{HTML}{E9F5F0}
\definecolor{prederr}{HTML}{FBEDE8}
\definecolor{gainpos}{HTML}{ACC8E3}
\definecolor{gainneg}{HTML}{ECCDCD}
\DeclareRobustCommand{\legendbox}[1]{%
  \begingroup
  \setlength{\fboxsep}{0pt}%
  \setlength{\fboxrule}{0.3pt}%
  \fcolorbox{black!45}{#1}{%
    \rule[-0.08em]{0pt}{0.65em}\rule{0.85em}{0pt}%
  }%
  \endgroup
}

\newcommand{\gain}[1]{%
  \ifdim #1pt<0pt
    \pgfmathsetmacro{\gainlevel}{min(100,abs(#1)/10*100)}%
    \edef\applygaincolor{%
      \noexpand\cellcolor{gainred!\gainlevel!white}}%
  \else
    \pgfmathsetmacro{\gainlevel}{min(100,#1/55*100)}%
    \edef\applygaincolor{%
      \noexpand\cellcolor{gainblue!\gainlevel!white}}%
  \fi
  \applygaincolor
  \pgfmathprintnumber[
    fixed,
    fixed zerofill,
    precision=1,
    showpos
  ]{#1}%
}
\usepackage[
    colorlinks=true,
    citecolor=blue,
    linkcolor=red,
    urlcolor=blue
]{hyperref}
\newcommand{\textgain}[2]{%
  \ifdim #1pt>0pt
    \textcolor{blue!65!black}{%
      \ensuremath{#1\!\pm\!#2}}%
  \else
    \ifdim #1pt<0pt
      \textcolor{red!70!black}{%
        \ensuremath{#1\!\pm\!#2}}%
    \else
      \ensuremath{#1\!\pm\!#2}%
    \fi
  \fi
}
\useunder{\uline}{\ul}{}
\newcommand{\cnnbackbone}{\shortstack[c]{Conv64F\\ResNet-12}}
\newcommand{\vitbackbone}{ViT-S}

\newcommand{\best}[1]{\textbf{#1}}
\newcommand{\second}[1]{\underline{#1}}
\newcommand{\paired}[2]{\shortstack[c]{#1\\#2}}
\newcolumntype{Y}{>{\raggedright\arraybackslash}X}

\begin{document}
\bstctlcite{IEEEexample:BSTcontrol}
\title{OmniSAR: A Unified Dataset and Benchmark for Few-Shot SAR Image Classification}

\author{Jiyao~Qin, Qiwei~Ma, Junjie Zhu, Xichuan Zhang, Ke~Yang, 

Puhong~Duan,~\IEEEmembership{Member,~IEEE}, Xudong~Kang, ~\IEEEmembership{Senior Member,~IEEE}

\thanks{Jiyao Qin and Qiwei Ma contributed equally to this work. Corresponding author: Ke Yang.}

\thanks{J. Qin, J. Zhu, X. Zhang, and K. Yang are with the Intelligent Game and Decision Lab (IGDL), Beijing 100094, China (e-mail: jiyao\_qin@163.com;  yangke13@nudt.edu.cn).}

\thanks{Q. Ma is with the School of Artificial Intelligence and Robotics, Hunan University, Changsha 410082, China, and also with the Intelligent Game and Decision Lab (IGDL), Beijing 100094, China (e-mail: maqiwei@hnu.edu.cn).}

\thanks{P. Duan and X. Kang are with the School of Artificial Intelligence and Robotics, Hunan University, Changsha 410082, China, and also with the Yuelushan Center for Industrial Innovation, Changsha 410082, China (e-mail: puhong\_duan@hnu.edu.cn; xudong\_kang@163.com).}
}

% The paper headers
\markboth{OmniSAR: A Unified Dataset and Benchmark for Few-Shot SAR Image Classification}%
{Qin: OmniSAR}

\maketitle

\begin{abstract}
Few-shot learning (FSL) offers a way to recognize new categories and adapt to new imaging conditions with only a few labeled examples. However, its development for synthetic aperture radar (SAR) image classification has been significantly limited by the absence of unified, publicly available, and large-scale datasets and benchmarks. According to the previous studies, existing datasets were developed for different target types and tasks, with inconsistent category definitions and evaluation protocols. To fill this gap, we introduce OmniSAR, a dataset comprising 287,190 images from 13 SAR sources, covering 103 fine-grained categories of aircraft, ships, vehicles, and ground objects. These categories are organized into a three-level taxonomy. We assess the value of OmniSAR by evaluating 22 representative methods based on convolutional neural networks (CNNs), pretrained vision transformers (ViTs), and vision-language models under six experimental settings. These settings cover novel-category recognition and transfer across semantic groups, sensors, and radar bands. The experiments indicate that SAR-trained CNNs provide strong baselines, while learned feature separation varies markedly across band settings. Pretrained ViTs are sensitive to support-set size. Class-name text offers no consistent accuracy gains in the evaluated CLIP adaptation methods. We hope that the diversity of OmniSAR and its benchmarks will support further research on few-shot SAR image classification. Code will be released at https://github.com/Kingel123/OmniSAR.
\end{abstract}


\section{Introduction}
\IEEEPARstart{D}{eep} learning has advanced image classification, object detection, and scene understanding, supported by large annotated datasets~\cite{deng2009imagenet,krizhevsky2012imagenet,he2016resnet,zhu2017deeprs}. However, conventional classifiers trained on a predefined set of classes may struggle to recognize novel classes from only a few labeled examples. Few-shot learning (FSL) addresses this problem by transferring knowledge from base classes to novel classes using a small labeled support set~\cite{vinyals2016matching,snell2017prototypical,finn2017maml,wang2020generalizing,hospedales2022metalearning}.
\begin{figure}[t!]
\centering
\centerline{\includegraphics[width=0.5\textwidth, keepaspectratio]{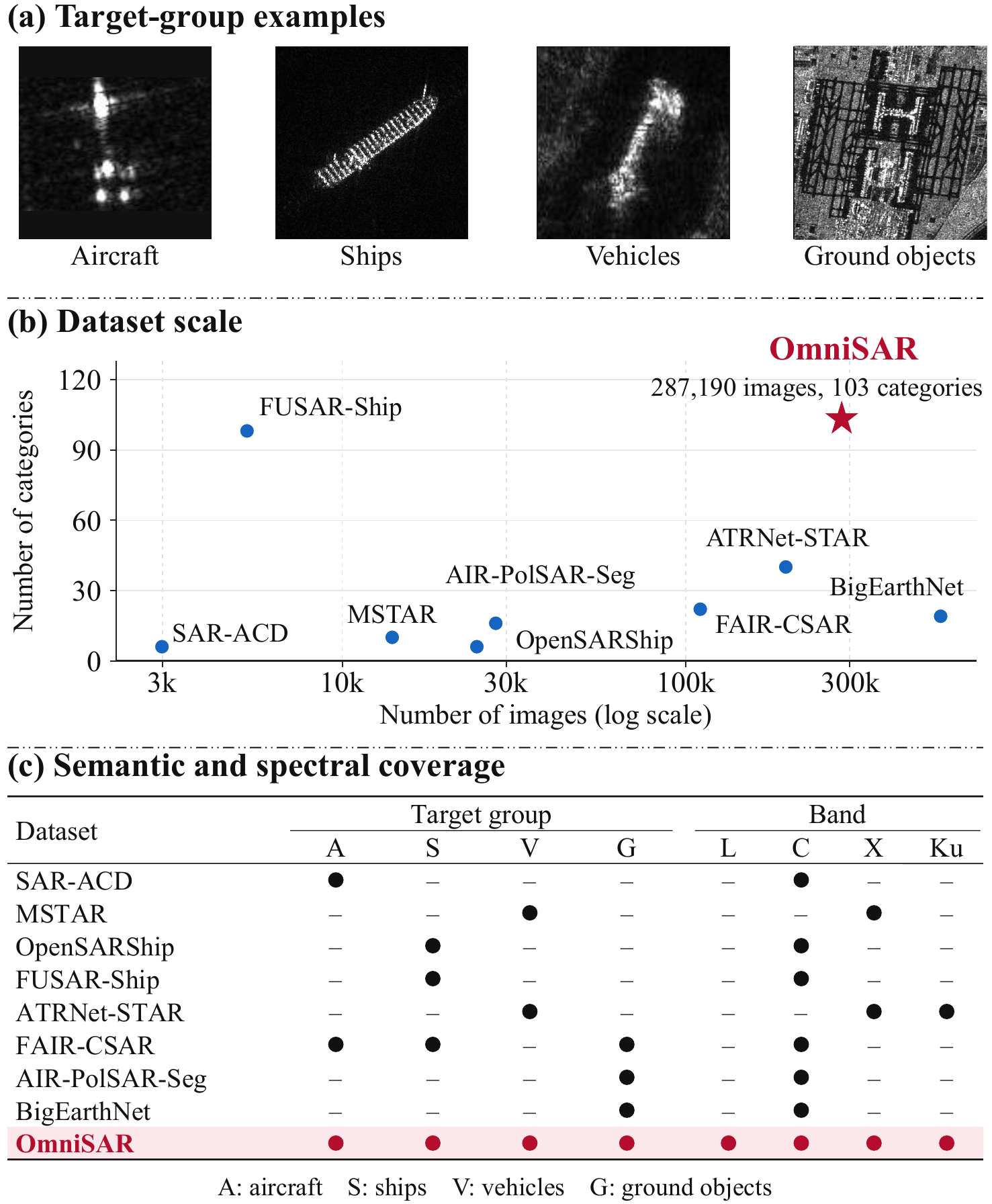}}
\caption{Comparison with representative SAR datasets. (a) Representative samples from the four target groups. (b) Image and category counts; the image axis uses a logarithmic scale. (c) Target-group and radar-band coverage. OmniSAR is highlighted in \textcolor{red!65!black}{red}.}
\label{fig:dataset-radar}
\end{figure}

\begin{figure}[t!]
\centering
\centerline{\includegraphics[width=0.5\textwidth, keepaspectratio]{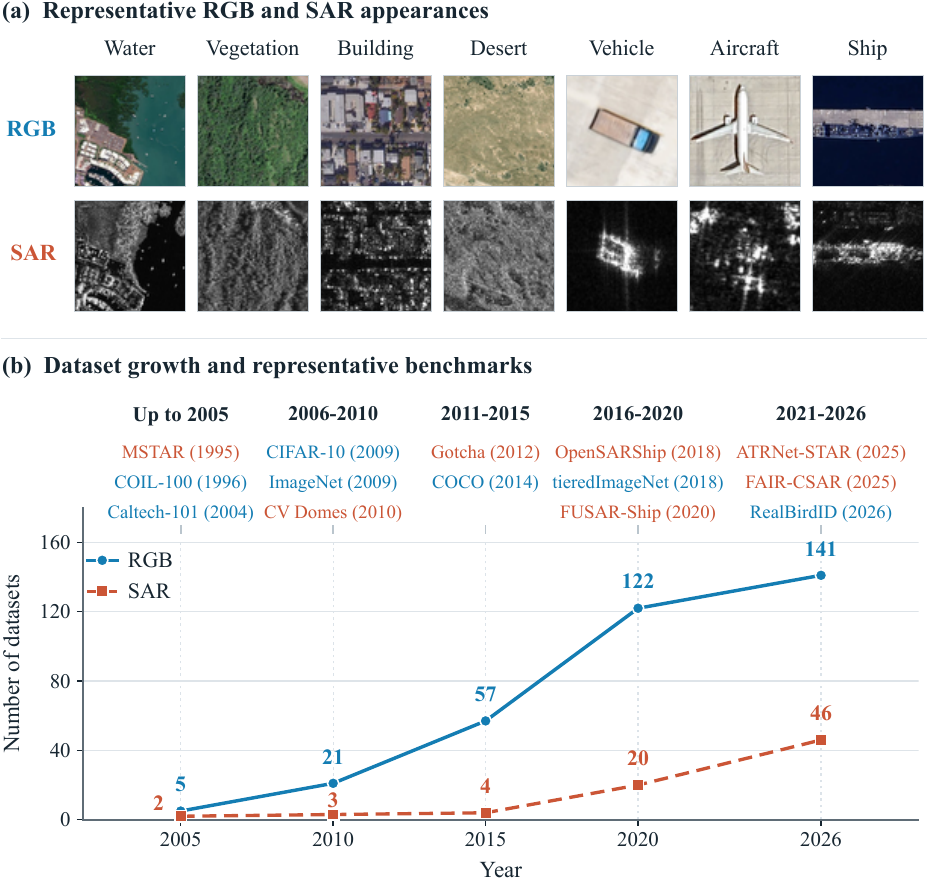}}
\caption{Optical and SAR data in context. (a) Representative scene and target appearances. (b) Historical counts of optical and SAR datasets compiled from published surveys~\cite{wang2026sarvlmsurvey,salari2022objectdatasets} and the authors\textquotesingle{} web searches.}
\label{fig:rgb_sar}
\end{figure}

FSL research in natural-image and optical remote-sensing domains has been supported by diverse datasets and established evaluation protocols~\cite{xia2017aid,cheng2017scene,sumbul2019bigearthnet,long2021millionaid,qiu2024fslrs}. Methods are evaluated on unseen categories and under distribution shifts using benchmarks such as Meta-Dataset, AIFS-DATASET, and cross-domain evaluation suites~\cite{triantafillou2020metadataset,li2022aifs,guo2020broader,koh2021wilds}. As an active microwave sensing modality, synthetic aperture radar (SAR) supports day-and-night, all-weather observation with limited dependence on illumination and cloud cover~\cite{moreira2013tutorial}. Its scattering measurements complement optical imagery in maritime surveillance, ground reconnaissance, and disaster assessment~\cite{zhu2017deeprs,li2021ssdd,wei2020hrsid}. However, large-scale SAR datasets for classification remain scarce, owing to the expense of collection and annotation. Existing data have also been collected using different sensors and radar bands for different target types and tasks, complicating their use in a common evaluation framework. Representative optical and SAR images and dataset counts over time are shown in Fig.~\ref{fig:rgb_sar}. A widely adopted benchmark combining diverse SAR target categories with consistent few-shot evaluation protocols has yet to be established.

\subsection{The Need for a SAR Dataset for Few-Shot Learning}
Most public SAR classification datasets have been developed for a specific application, such as vehicle, aircraft, ship, or land-cover recognition~\cite{saracd2022,huang2018opensarship,hou2020fusarship,shi21fusarmap,wang22airporsar}. Their limited label spaces and inconsistent annotation granularity constrain evaluation across target groups. A SAR dataset for FSL should therefore combine broad semantic coverage and fine-grained labels, with samples from diverse sensors and radar bands.

\subsection{The Need for a Unified SAR Few-Shot Learning Benchmark}
\label{sec:intro-benchmark}
SAR datasets differ in category definitions, image formats, sensing bands, and train--test protocols~\cite{liu2026atrnetstar,wu2024fair,wang2025airpolsar2}. These differences complicate task construction and comparisons between methods. A unified benchmark is therefore needed, with explicit data partitions and consistent evaluation protocols for both novel-category recognition and transfer across acquisition conditions.

%comparision of sar and natual
% Comparison of OmniSAR with representative SAR classification datasets.

\subsection{The Need for Algorithmic Evaluation on SAR Data}
\label{sec:intro-evaluation}
Practical SAR recognition requires both adaptation to unseen categories and transfer across acquisition conditions. However, performance on natural or optical imagery does not establish performance on SAR. Speckle, viewpoint sensitivity, and within-class scattering variation create distinct recognition challenges~\cite{saracd2022,chen2016deepatr,tuia2016domain,rostami2019sar}. Representative methods therefore need to be evaluated systematically on SAR data to understand their strengths and limitations under these conditions.

To address these issues, we introduce OmniSAR, a dataset and benchmark for few-shot SAR image classification. OmniSAR brings aircraft, ships, vehicles and ground objects from 13 SAR sources into a common classification framework. Six evaluation settings are defined with explicit data partitions and standardized protocols, and 22 representative methods are evaluated. Fig.~\ref{fig:dataset-radar} compares OmniSAR with MSTAR~\cite{diemunsch1998mstar}, SAR-ACD~\cite{saracd2022}, OpenSARShip~\cite{huang2018opensarship}, ATRNet-STAR~\cite{liu2026atrnetstar}, FUSAR-Ship~\cite{hou2020fusarship}, and FAIR-CSAR~\cite{wu2024fair} in dataset scale, category diversity and target-group and band coverage. Table~\ref{tab:source-datasets} summarizes the 13 sources, and Fig.~\ref{fig:omnisar-taxonomy} presents the resulting hierarchy.

The main contributions are as follows:
\begin{itemize}
    \item We construct OmniSAR, a multi-band, multi-category, and multi-sensor SAR classification dataset comprising 287,190 images from 13 SAR sources. It covers 103 fine-grained categories of aircraft, ships, vehicles and ground objects, with imagery acquired by airborne and spaceborne sensors across the L, C, X, and Ku bands. 

    \item We propose a few-shot SAR classification benchmark on OmniSAR, comprising six evaluation settings for recognizing unseen categories and adapting to new acquisition conditions. The benchmark provides evaluation protocols and baseline references for future research on few-shot SAR image classification.

    \item We evaluate 22 representative methods on OmniSAR, covering convolutional neural networks (CNNs), pretrained vision transformers (ViTs) and vision--language models. Based on the quantitative results, we discuss their strengths and limitations and identify potential research directions for few-shot SAR image classification.
\end{itemize}

The rest of this paper is organized as follows. Section~\ref{sec:related-work} reviews related work on few-shot visual recognition, SAR datasets and learning-based SAR recognition. Section~\ref{sec:construction} describes the construction of OmniSAR and its six evaluation settings. Section~\ref{sec:experimental setup} presents the experimental protocols and baseline methods. Section~\ref{sec:results} reports the results and discusses. Finally, Section~\ref{sec:conclusion} provides the conclusion of this article.

\section{Related Work}
\label{sec:related-work}
This section reviews few-shot learning paradigms, SAR image datasets and SAR recognition benchmarks.

\begin{table*}[t]
  \centering
  \caption{Sources used to construct OmniSAR. C/S/V/G denote aircraft/ships/vehicles/ground objects. Image-size ranges cover both spatial dimensions. Counts follow the specified source versions and their original sampling units. ``--'' denotes metadata that could not be confirmed.}
  \label{tab:source-datasets}
  \scriptsize
  \renewcommand{\arraystretch}{1.14}
  \setlength{\tabcolsep}{2pt}
  \begin{tabular*}{\textwidth}{@{\extracolsep{\fill}}lccccccccc@{}}
    \hline
    Dataset & Year & Target & Platform & Band & Pol. & \# Classes & Res. (m) & Img. Size & \# Img. \\
    \hline\hline
    MSTAR & 1995 & V & Airborne & X & single & 10 & 0.3 & 128--193 & 14,557 \\
    OpenSARShip & 2018 & S & Sentinel-1A & C & dual & 16 & 2.7--22 & 9--445 & 26,679 \\
    FUSAR-Ship 1.0 & 2020 & S & GF-3 & C & single & 99 & 1--3 & 256--512 & 5,243 \\
    RSDD-SAR & 2022 & S & GF-3/TSX & C/X & single & 1 & 2--20 & 512 & 7,000 \\
    SRSDD-V1.0 & 2021 & S & GF-3 & C & single & 6 & 1 & 1024 & 666 \\
    FUSAR-Map & 2021 & G & GF-3 & C & single & 4 & 3 & 1024 & 610 \\
    SAR-ACD & 2022 & C & GF-3 & C & single & 6 & 1 & 32--200 & 3,032 \\
    MSAR-1.0 & 2022 & C/S/G & GF-3/HISEA-1 & C & quad & 4 & $\leqslant 1$ & 256 & 28,449 \\
    SAR-Airport-1.0 & 2022 & G & Sentinel-1B & C & dual & 1 & 10 & 2048 & 624 \\
    FAIR-CSAR & 2025 & C/S/G & GF-3 & C & single/dual & 22 & 1--5 & 1024 & 106,672 \\
    ATRNet-STAR & 2025 & V & UAV/Airborne & X/Ku & quad & 40 & 0.12--0.15 & 128 & 194,324 \\
    AIR-PolSAR-Seg-2.0 & 2025 & G & GF-3 & C & quad & 6 & 8 & 512 & 24,672 \\
    LC-SAR & 2025 & S/G & Multi-spaceborne & L/C/X & -- & 24 & -- & 256 & 85,062 \\
    \hline
    OmniSAR & 2026 & C/S/V/G & Multi-source & L/C/X/Ku & Mixed & 103 & Mixed & 5--1264 & 287,190 \\
    \hline
  \end{tabular*}
\end{table*}

% Comparison of OmniSAR with representative SAR classification datasets.

\subsection{Few-Shot Visual Recognition}
\label{sec:related-fsl}
Few-shot visual recognition aims to recognize novel categories from a small labeled support set by transferring knowledge learned from base categories~\cite{wang2020generalizing,hospedales2022metalearning}. In metric-based methods, query images are classified by comparison with the support samples in a learned feature space. ProtoNet represents each class by the mean of its support embeddings~\cite{snell2017prototypical}, whereas DN4 retains local descriptors for image-to-class matching~\cite{li2019dn4}. Support--query interactions are explicitly modeled by CAN through cross-attention~\cite{hou2019can}, and task-specific embeddings are obtained in FEAT using a set-to-set transformer~\cite{ye2020feat}. DeepBDC instead uses Brownian distance covariance to capture dependencies between feature dimensions~\cite{xie2022deepbdc}.

Another line of research studies how model parameters should be adapted to a new task. ANIL restricts inner-loop updates to the classifier, while BOIL updates the feature extractor and keeps the classifier fixed~\cite{omnisar_raghu2020anil,omnisar_oh2021boil}. The role of representation learning is also emphasized in RFS and Meta-Baseline: RFS studies the transferability of learned embeddings, while Meta-Baseline combines supervised pretraining with episodic learning~\cite{tian2020rfs,chen2021metabaseline}. With pretrained vision transformers, PMF combines pretraining, meta-training, and fine-tuning, and MEM-FS uses masked embedding modeling for domain adjustment~\cite{hu2022pushing,walsh2023memfs}. Other adaptation strategies include the lightweight feature transformation in DIPA, continuity disruption in ReCIT, and random registers in REAP~\cite{Perera_2024_CVPR,yi2025recit,yi2025reap}.

Few-shot recognition has also been studied in optical remote sensing. Hybrid contrastive prototypical learning and HCPNet investigate class representations for scene classification~\cite{zhu2023hybrid,zhu2023hcpnet}, while Zhu et al.~\cite{zhu2024mvp} explore meta visual prompt tuning. More generally, prompt-based and parameter-efficient adaptation for few-shot image classification is investigated by Song et al.~\cite{song2023vppt,song2023pvp}.

Vision--language pretraining provides an additional source of transferable knowledge. CLIP learns image and text representations through image--text supervision~\cite{radford2021clip}. For few-shot adaptation, CoOp learns textual prompts, Tip-Adapter constructs a cache from support samples, and ProKeR uses regularized kernel prediction~\cite{zhou2022coop,zhang2022tipadapter,zhang2025proker}. MMTP further explores multi-textual prompt tuning through meta-learning~\cite{sun2025mmtp}. In these methods, textual class information is incorporated alongside labeled support images for few-shot prediction.

\subsection{SAR Image Datasets}
\label{sec:related-datasets}
Existing SAR datasets have been developed for several target types and recognition tasks. MSTAR and ATRNet-STAR provide vehicle imagery, while SAR-ACD and SAR-AIRcraft-1.0 support aircraft recognition~\cite{diemunsch1998mstar,liu2026atrnetstar,saracd2022,sun2023saraircraft}. Ship classification data are provided by OpenSARShip and FUSAR-Ship~\cite{huang2018opensarship,hou2020fusarship}. Detection and instance annotations are available in SSDD, HRSID, MSAR-1.0, RSDD-SAR, and SRSDD~\cite{li2021ssdd,wei2020hrsid,xia2022crtranssar,xu2022rsdd,lei2021srsdd}. FUSAR-Map and AIR-PolSAR-Seg extend these resources to land-cover interpretation~\cite{shi21fusarmap,wang22airporsar,wang2025airpolsar2}.

These datasets provide complementary target coverage but differ in category definitions, annotation formats, and acquisition conditions. Their joint use for few-shot classification requires consistent sample construction, label mapping, and evaluation partitions.

\subsection{Learning-Based SAR Recognition}
Few-shot SAR recognition has been investigated through cross-domain transfer, graph reasoning, sequence modeling, deep-kernel learning, and pretraining~\cite{rostami2019sar,li2020gnn,wang2021convbilstm,li2022deepkernel,zhang2023pretraining,chen2023globalmodel}. These studies explore how recognition can be learned with limited target labels. Related efforts to reduce annotation requirements include objectness-consistent representations and end-to-end weakly supervised detection~\cite{yang2020objectness,yang2019precise}. Within SAR detection, PointSARShip uses slice-guided point supervision for oriented ship localization~\cite{11793840}. These detection studies address economical localization annotations, whereas the present work focuses on classification from few labeled examples.

Language-guided remote-sensing research has introduced further data resources and learning approaches. He et al.~\cite{he2026mpgi,he2025rsclip} investigate image--text dataset construction for optical remote sensing using multimodal language models. SARVLM, SAR-TEXT, and SARCLIP extend image--text learning and language-guided interpretation to SAR imagery~\cite{ma2025sarvlm,he2025sartext,sarclip2025}. Cheng et al.~\cite{11464332} use reinforcement learning with AI feedback to improve SAR image descriptions, while recent diagnostic evaluations examine domain-specific and general-purpose multimodal models in remote sensing~\cite{ma2026mllmremote}.

These learning strategies require systematic evaluation on SAR tasks covering diverse target categories and imaging conditions. To support such evaluation, OmniSAR brings together multiple SAR sources and defines common data partitions and explicit protocols for novel-category recognition and acquisition-domain adaptation.

\section{OmniSAR Benchmark Construction}
\label{sec:construction}
\begin{figure*}[t!]
\centering
\centerline{\includegraphics[width=1.0\textwidth, keepaspectratio]{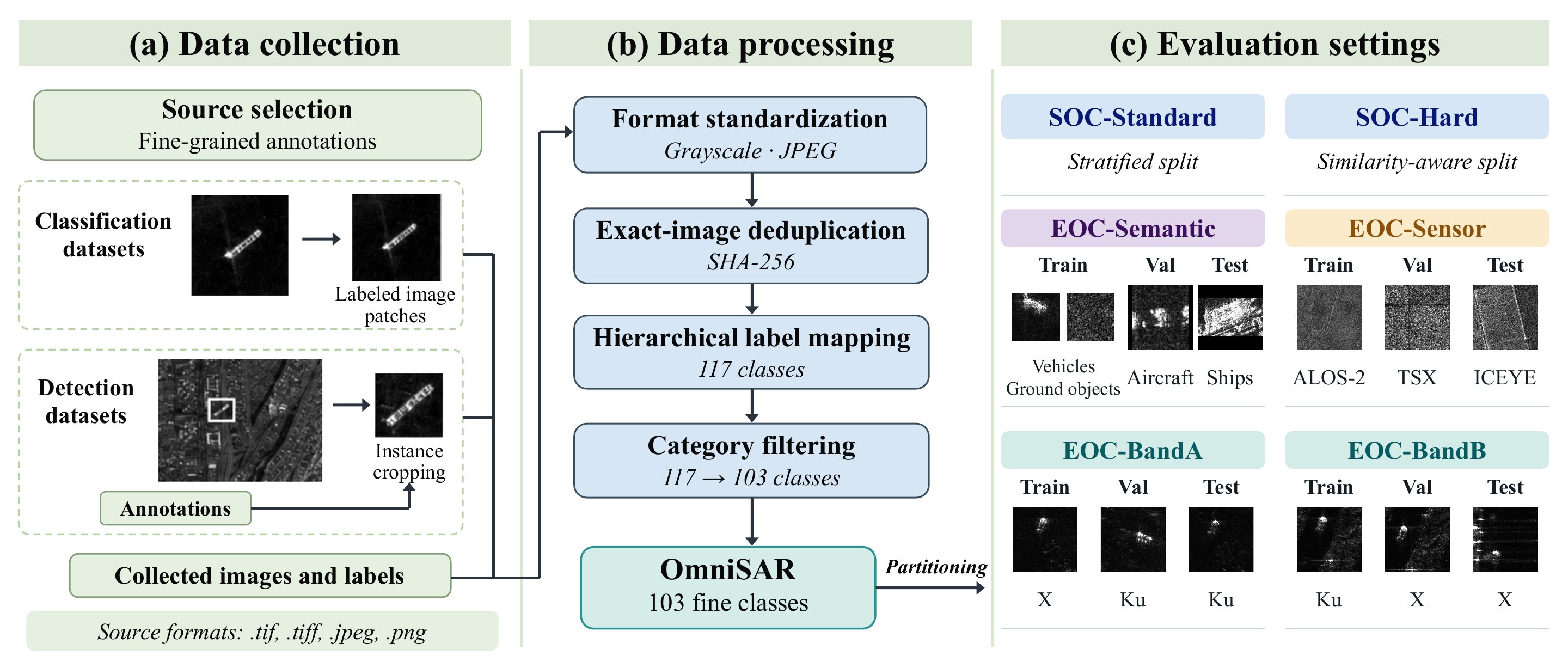}}
\caption{Construction of OmniSAR and its six evaluation settings. Instance extraction and format standardization are followed by content verification, duplicate and label-conflict resolution, hierarchical mapping, and filtering. Fixed manifests define the training, validation, and test partitions.}
\label{fig:omnisar-construction}
\end{figure*}

OmniSAR is proposed as a classification dataset and benchmark with six evaluation settings and common reporting protocols. As shown in Fig.~\ref{fig:omnisar-construction}, construction proceeds from source selection and instance extraction to format standardization, content and provenance checks, hierarchical category mapping, filtering, and fixed partitioning.
%construct OmniSAR

\subsection{Data Sources}
\label{sec:data-sources}
OmniSAR is constructed from 12 public datasets and the proprietary LC-SAR scene collection~\cite{zhao2025lcsar}. Vehicle and aircraft samples are provided by MSTAR, ATRNet-STAR, SAR-ACD, and FAIR-CSAR~\cite{diemunsch1998mstar,liu2026atrnetstar,saracd2022,wu2024fair}, while five maritime datasets supply ship categories~\cite{huang2018opensarship,hou2020fusarship,xia2022crtranssar,xu2022rsdd,lei2021srsdd}. Ground-object and scene coverage is extended by FUSAR-Map, SAR-Airport-1.0, and AIR-PolSAR-Seg-2.0~\cite{shi21fusarmap,wang2022benchmark,wang2025airpolsar2}. LC-SAR also provides the ALOS-2, TerraSAR-X, and ICEYE imagery used in EOC-Sensor. These sources span classification, automatic target recognition, detection, and semantic segmentation; their metadata and setting-specific partitions are summarized in Tables~\ref{tab:source-datasets} and~\ref{tab:benchmark-overview}.

Sources are selected based on the availability of usable imagery, category annotations, and relevant acquisition metadata. Their reported counts may refer to scenes or target chips. Final classification counts are determined after instance extraction, duplicate removal, and category filtering.

\subsection{Sample Construction and Standardization}
\label{sec:sample-construction}

\subsubsection{Instance construction}
Classification images and target-recognition chips are used directly as samples. For detection datasets, annotated targets are cropped from the source scenes. For segmentation datasets, image patches obtained after slicing are added to the classification pool with labels derived from the segmentation annotations. Quadrilateral detection annotations are converted to axis-aligned bounding boxes using the minimum and maximum vertex coordinates. Each detection crop is expanded by 20 pixels on all sides to retain nearby scattering context, with the expanded region clipped to the image boundary.

\subsubsection{Format standardization and duplicate removal}
Images from TIFF, PNG, and JPEG sources are converted to grayscale JPEG files at quality 95. Exact duplicates are identified using SHA-256 hashes computed from image dimensions and decoded pixel values, with consistent RGB decoding applied to all images. Within each category, only one copy of each duplicated image is retained. If identical image content is assigned to different categories, all corresponding copies are discarded.

Source scene and crop identifiers are traced where available, and perceptual hashes and pixel-similarity scores are used to flag near-identical images for inspection. Each retained sample is recorded in a common CSV manifest using its category and complete source-relative path. Image-folder and JSON versions are generated from this manifest, keeping sample identities, labels, and partition assignments consistent across implementations.

\subsubsection{Three-level taxonomy and category filtering}
The categories are organized into a three-level taxonomy: \textit{target group--semantic subgroup--fine-grained category}. Aircraft, ships, vehicles, and ground objects form the four target groups, containing 5, 4, 5, and 6 semantic subgroups, respectively. Compatible labels from different sources are mapped to a shared vocabulary. Semantic subgroups organize related categories, while individual fine-grained categories remain separate classification labels. For example, A220, A320\_321, and Boeing737 are grouped as narrow-body airliners, whereas Cargo, Bulk\_Carrier, Container\_Ship, and Tanker are grouped as merchant cargo vessels.

\begin{figure*}[t!]
\centering
\centerline{\includegraphics[width=1.0\textwidth, keepaspectratio]{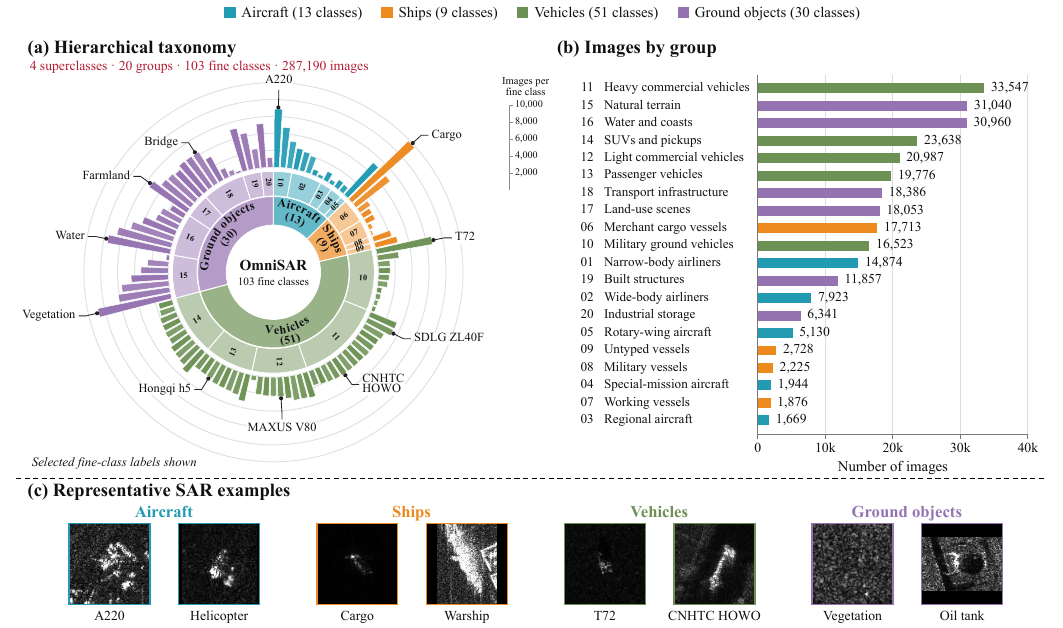}}
\caption{Taxonomy and sample distribution of OmniSAR. (a) Three-level hierarchy; outer bars indicate category sizes. (b) Image counts for the 20 semantic subgroups. (c) Representative samples. Colors identify the four target groups.}
\label{fig:omnisar-taxonomy}
\end{figure*}

After data cleaning, categories with fewer than 200 valid images and the miscellaneous \textit{Other} category are excluded, reducing the initial 117 categories to 103. The complete taxonomy and representative samples are shown in Fig.~\ref{fig:omnisar-taxonomy}.

%total OmniSAR data 
\subsection{Evaluation Setting Design}
\label{sec:setting-design}
Six settings are designed for standard operating conditions (SOC) and extended operating conditions (EOC), as summarized in Fig.~\ref{fig:omnisar-construction} and Table~\ref{tab:benchmark-overview}. SOC-Standard, SOC-Hard, and EOC-Semantic use disjoint categories, whereas EOC-Sensor and EOC-BandA/B retain category identities across acquisition domains. Validation follows the corresponding category or domain split, aligning model selection with the evaluated transfer condition.

\subsubsection{SOC-Standard (stratified novel-category recognition)}
The 103 categories are partitioned into 65 training, 18 validation, and 20 test categories using stratification by target group and random seed 42. All four target groups are represented in each partition, while fine-grained categories remain mutually exclusive. Stratification preserves target-group coverage without enforcing equal image counts. The sample counts are reported in Table~\ref{tab:benchmark-overview}.

\begin{table*}[t]
  \centering
  \caption{Partitions of OmniSAR. SOC-Standard, SOC-Hard, and EOC-Semantic use disjoint categories. Sensor and band settings retain shared categories across domains; BandA/B use matched per-class target quotas.}
  \label{tab:benchmark-overview}
  \scriptsize
  \renewcommand{\arraystretch}{1.15}
  \setlength{\tabcolsep}{3pt}
  \begin{tabular*}{\textwidth}{@{\extracolsep{\fill}}lccclccl@{}}
    \hline
    Setting & Set & Classes / Images & Domain & Setting & Set & Classes / Images & Domain \\
    \hline\hline
    \multirow{3}{*}{SOC-Standard} & Train & 65 / 190,395 & \multirow{3}{*}{Stratified} & \multirow{3}{*}{EOC-Sensor} & Train & 10 / 9,774 & ALOS-2 \\
      & Val & 18 / 37,619 & & & Val & 10 / 11,533 & TerraSAR-X \\
      & Test & 20 / 59,176 & & & Test & 10 / 7,125 & ICEYE \\
    \hline
    \multirow{3}{*}{SOC-Hard} & Train & 62 / 157,105 & \multirow{3}{*}{Similarity-aware} & \multirow{3}{*}{EOC-BandA} & Train & 40 / 69,612 & X \\
      & Val & 18 / 56,924 & & & Val & 40 / 5,565 & Ku \\
      & Test & 23 / 73,161 & & & Test & 40 / 22,198 & Ku \\
    \hline
    \multirow{3}{*}{EOC-Semantic} & Train & 40 / 132,288 & Vehicle \& ground & \multirow{3}{*}{EOC-BandB} & Train & 40 / 27,763 & Ku \\
      & Val & 13 / 31,540 & Aircraft & & Val & 40 / 5,565 & X \\
      & Test & 9 / 24,542 & Ship & & Test & 40 / 22,198 & X \\
    \hline
  \end{tabular*}
\end{table*}

\subsubsection{SOC-Hard (similarity-aware novel-category recognition)}
The same image pool is repartitioned into 62 training, 18 validation, and 23 test categories to emphasize visually confusable targets. Category selection combines representation similarity, visual resemblance, and semantic relatedness, followed by manual screening of representative SAR samples. Closely related aircraft types, commercial vessels, and civilian vehicle models are included in the test set, supporting fine-grained evaluation with limited supervision. Image counts are given in Table~\ref{tab:benchmark-overview}.

\subsubsection{EOC-Semantic (transfer across target groups)}
Nineteen vehicle and 21 ground-object categories are used for training, all 13 aircraft categories for validation, and all 9 ship categories for testing. The partitions contain 132,288, 31,540, and 24,542 images, respectively. Both category identities and broad target semantics are varied between partitions. Model selection is performed on aircraft categories outside the training target groups, and transfer from land targets to maritime targets is assessed on ship categories.

\subsubsection{EOC-Sensor (cross-sensor domain adaptation)}
EOC-Sensor is constructed from a sensor-stratified subset of LC-SAR within the main OmniSAR classification pool, retaining a shared ground-object label space across acquisition domains. Training, validation, and test imagery are obtained from ALOS-2, TerraSAR-X, and ICEYE, respectively. The partitions contain 9,774, 11,533, and 7,125 images across ten categories, with at least 100 images per selected sensor--category pair. These 28,432 images are included in the 287,190-image main pool. Category identities remain fixed, and each test episode provides labeled ICEYE support images for target-domain adaptation. ALOS-2 contributes L-band observations, whereas TerraSAR-X and ICEYE contribute X-band observations. The setting therefore captures the combined acquisition differences associated with these sensor domains.

\subsubsection{EOC-BandA (X-to-Ku transfer)}
Forty ATRNet-STAR vehicle categories shared by the X and Ku bands are retained. The X-band training partition contains 69,612 images; disjoint Ku-band validation and test subsets contain 5,565 and 22,198 images. Annotation consistency is maintained through a common source collection and category vocabulary while the radar band is changed.

\subsubsection{EOC-BandB (Ku-to-X transfer)}
The transfer direction is reversed for the same 40 categories. A total of 27,763 Ku-band images are used for training; 5,565 and 22,198 X-band images are used for validation and testing, respectively. Per-class target quotas are matched to those in EOC-BandA, while source training sizes differ. Target-band validation is used for model selection in both settings, and a small labeled target-domain support set is supplied at test time. 

\subsection{Dataset Statistics and Characteristics}
\label{sec:dataset-statistics}
OmniSAR contains 287,190 images from 103 fine-grained categories. As shown in Fig.~\ref{fig:omnisar-taxonomy}, aircraft, ships, vehicles, and ground objects account for 13, 9, 51, and 30 categories, with 31,540, 24,542, 114,471, and 116,637 images, respectively. The labels reflect the characteristics of each target group: aircraft and vehicle categories often distinguish specific models, ship categories describe vessel types or functions, and ground-object categories include terrain, infrastructure, and scenes.

The number of images varies across categories, ranging from 223 for \textit{Tug} to 9,862 for \textit{Cargo}. Vehicles account for the largest number of categories, whereas ground objects contain the most images. This uneven distribution reflects the composition of the source datasets. Nevertheless, every retained category contains enough samples to construct disjoint support and query sets under the adopted few-shot evaluation protocols.

\section{Experimental Setup}
\label{sec:experimental setup}
We evaluate 22 methods in three tracks: CNN-based FSL (CNN-FSL), ViT-based FSL (ViT-FSL), and vision--language few-shot adaptation (VLM-FSA). Each track uses fixed data partitions and specified backbone configurations.

\subsection{Evaluation Protocols}
For CNN and ViT methods, each $N$-way $K$-shot episode contains $K$ labeled support images and 15 query images per class, with no overlap between support and query sets. The reported results use $N=5$ and $K\in\{1,5\}$. Each configuration is evaluated over five rounds of 600 sampled episodes, totaling 3,000 test episodes. Within this protocol, SOC-Standard, SOC-Hard, and EOC-Semantic hold out category identities. EOC-Sensor and EOC-BandA/B hold out acquisition domains while retaining category names. Test episodes provide labeled target-domain support examples. Validation data support checkpoint selection and hyperparameter tuning; test data are reserved for final evaluation.

CLIP-based methods use one or five support images per class and predict over all target categories: 20 for SOC-Standard, 23 for SOC-Hard, 9 for EOC-Semantic, 10 for EOC-Sensor, and 40 for each band setting. Each method follows its specified adaptation procedure. These results are reported separately because their candidate label spaces differ from those of five-way CNN/ViT episodes.

\begin{table}[t]
  \centering
  \caption{Classification of the evaluated CNN and ViT methods, ordered by year within each category. ViT-ProtoNet$^{\dagger}$ uses the ProtoNet classifier with a DINO-initialized ViT-S encoder.}
  \label{tab:method-taxonomy}
  \scriptsize
  \renewcommand{\arraystretch}{1.2}
  \setlength{\tabcolsep}{3pt}
  \begin{tabularx}{\columnwidth}{@{}p{0.37\columnwidth}Y@{}}
    \hline
    Category & Methods \\
    \hline\hline
    Non-episodic / transfer-based & RFS (2020), Meta-Baseline (2021), DIPA (2024), ReCIT (2025), REAP (2025) \\
    \hline
    Meta-learning-based & ANIL (2020), BOIL (2021) \\
    \hline
    Metric-learning-based & ProtoNet (2017), ViT-ProtoNet$^{\dagger}$, DN4 (2019), CAN (2019), FEAT (2020), DeepBDC (2022) \\
    \hline
    Hybrid meta-learning and transfer & PMF (2022) \\
    \hline
    Generative feature modeling & MEM-FS (2023) \\
    \hline
  \end{tabularx}
\end{table}

\subsection{Compared Methods and Backbones}
\label{sec:compared-methods}
The CNN and ViT methods are categorized by their main learning strategies in Table~\ref{tab:method-taxonomy}.
Nine CNN-based methods are evaluated: ProtoNet~\cite{snell2017prototypical}, DN4~\cite{li2019dn4}, CAN~\cite{hou2019can}, RFS~\cite{tian2020rfs}, FEAT~\cite{ye2020feat}, ANIL~\cite{omnisar_raghu2020anil}, BOIL~\cite{omnisar_oh2021boil}, Meta-Baseline~\cite{chen2021metabaseline}, and DeepBDC~\cite{xie2022deepbdc}. Each method is implemented with both Conv64F and ResNet-12, without external pretrained weights, to examine the effect of the backbone under the same learning method.

For pretrained ViTs, we consider ViT-ProtoNet, PMF~\cite{hu2022pushing}, MEM-FS~\cite{walsh2023memfs}, DIPA~\cite{Perera_2024_CVPR}, ReCIT~\cite{yi2025recit}, and REAP~\cite{yi2025reap}. All six methods use ViT-S with the same DINO initialization pretrained on ImageNet-1K~\cite{caron2021dino}, followed by their respective training and adaptation procedures.

The vision--language methods include CoOp~\cite{zhou2022coop}, Tip-Adapter~\cite{zhang2022tipadapter}, ProKeR~\cite{zhang2025proker}, 2SFS~\cite{farina2025rethinking}, TOGA~\cite{mohammad2026training}, SD-LoRA~\cite{mohammad2026sdlora}, and Few-shot-CLIP-SGD~\cite{mrabah2026full}. These methods share the OpenAI CLIP ViT-B/16 model, pretrained on approximately 400 million image--text pairs~\cite{radford2021clip}, and follow their respective adaptation procedures. 

\subsection{Implementation Details}
\label{sec:implementation-details}
SAR images are resized to $84\times84$ for Conv64F/ResNet-12 and $224\times224$ for ViT-S/CLIP, with consistent interpolation and normalization within each track. CNN implementations are based on LibFewShot~\cite{li2023libfewshot}. Episodically trained CNN/ViT methods use 100 epochs and 2,000 episodes per epoch; supervised and CLIP methods retain their specified objectives and adaptation schedules. Optimization follows the corresponding implementation, with model selection on validation data. Five evaluation rounds resample tasks from the same trained model. Cross-track comparisons concern complete training and adaptation configurations rather than architecture alone.

\subsubsection{Trained feature diagnostics}
The backbone effects in Fig.~\ref{fig:feature_analysis} are examined using the saved five-shot ProtoNet checkpoints for EOC-BandA, EOC-BandB, and EOC-Semantic. Conv64F and ResNet-12 are evaluated with their training-specific preprocessing and stored batch-normalization statistics. Within each setting, the same 100 test images from each of five selected categories are used for both backbones. BandA/B use Buick Excelle GT, Buick GL8, CNHTC HOWO, Chang'an CS75 Plus, and Chang'an Starlight 4500, with their respective target-band images. Semantic uses Bulk Carrier, Cargo, Container Ship, Dredger, and Fishing, selected as the first five eligible labels in alphabetical order. The listed order defines C1--C5 in the figure. Features are reduced by PCA to 50 dimensions and independently projected by t-SNE using perplexity 30 and seed 42. Silhouette scores are computed from the original embeddings of the displayed samples.

To complement the projections, 600 paired five-way five-shot episodes are sampled from all eligible target test categories, with 15 queries per class and identical support/query identities across backbones. For a query $q$, the relative prototype margin is
\begin{equation}
m(q)=\frac{d_{\mathrm{neg}}(q)-d_{\mathrm{true}}(q)}{d_{\mathrm{neg}}(q)+d_{\mathrm{true}}(q)+\epsilon},
\label{eq:prototype-margin}
\end{equation}
where $d_{\mathrm{true}}$ and $d_{\mathrm{neg}}$ are squared Euclidean distances to the correct prototype and nearest incorrect prototype, respectively, and $\epsilon=10^{-12}$. Prototypes are support means in the unnormalized embedding space. A positive margin indicates a correct nearest-prototype decision. The empirical distributions summarize query-averaged margins for each episode. This fixed-checkpoint diagnostic complements the main benchmark evaluation.

\subsubsection{Paired text ablation}
We compare Tip-Adapter and ProKeR with and without class-name text to examine its contribution to SAR classification. The CLIP ViT-B/16 encoders are frozen, and the text prompt is ``a SAR image of a \{class\}.'' All target categories are included. For each of 50 random draws, five support images and four additional labeled validation images are sampled per class; the remaining images form the query set. One-shot support is selected from the five-shot support set, with the validation and query sets kept unchanged. Each configuration therefore uses $K$ support labels and four validation labels per class. Both predictors use identical visual features and deterministic preprocessing without support augmentation.

Hyperparameters are selected on the validation set for the predictor with text and then held fixed for its visual-only counterpart. For Tip-Adapter, the text-score branch is removed. For ProKeR, textual priors are removed from both the support residual and query prediction, and the model is re-solved. The accuracy difference is computed as
\begin{equation}
\Delta_{\mathrm{text}}
=
\mathrm{Acc}_{\mathrm{visual+text}}
-
\mathrm{Acc}_{\mathrm{visual}}.
\end{equation}
We report the mean difference and its paired 95\% Student-$t$ confidence interval over the 50 draws. This comparison measures the effect of removing class-name text under the selected hyperparameters. Both variants retain the same CLIP visual encoder pretrained with image--text supervision.

\subsection{Evaluation Metrics}
\label{sec:evaluation-metrics}
Performance is measured by top-1 accuracy. For a CNN/ViT episode with $N$ classes and $15N$ queries,
\begin{equation}
\mathrm{Acc}=\frac{1}{15N}\sum_{i=1}^{15N}\mathbb{I}(\hat{y}_i=y_i)\times100\%,
\end{equation}
where $y_i$ and $\hat{y}_i$ are the ground-truth and predicted labels, and $\mathbb{I}$ is the indicator function. CNN/ViT tables report mean episodic accuracy; the VLM table reports all-class accuracy under its separate protocol. Differences are expressed in percentage points.

% Main results: one table for SOC and one for EOC avoids a 10-column, unreadable table.
% Report 5-way in the main paper and reproduce this pair for 10-way in the appendix.
\begin{table}[t]
  \centering
  \caption{Five-way SOC accuracy (\%). Paired CNN entries show Conv64F above ResNet-12; ViT methods use DINO-initialized ViT-S. Bold and underlined values mark the best and second-best results per column across all configurations.}
  \label{tab:soc-main}
  \scriptsize
  \renewcommand{\arraystretch}{1.2}
  \begin{tabular*}{\columnwidth}{@{\extracolsep{\fill}}llcccc@{}}
    \hline
    \multirow{2}{*}{Method} & \multirow{2}{*}{Backbone} & \multicolumn{2}{c}{SOC-Standard} & \multicolumn{2}{c}{SOC-Hard} \\
    \cline{3-4}\cline{5-6}
     &  & 1-shot & 5-shot & 1-shot & 5-shot \\
    \hline\hline
    \multicolumn{6}{l}{\textit{CNN-FSL}} \\
    ProtoNet (2017) & \cnnbackbone & \paired{52.53}{68.58} & \paired{74.40}{74.08} & \paired{55.87}{61.22} & \paired{62.30}{69.77} \\
    DN4 (2019) & \cnnbackbone & \paired{70.89}{\second{83.04}} & \paired{82.60}{\second{91.20}} & \paired{57.24}{61.80} & \paired{64.29}{\second{70.06}} \\
    CAN (2019) & \cnnbackbone & \paired{72.20}{\best{85.21}} & \paired{81.82}{\best{91.22}} & \paired{56.89}{\best{63.01}} & \paired{61.54}{69.31} \\
    RFS (2020) & \cnnbackbone & \paired{61.75}{78.70} & \paired{76.45}{89.91} & \paired{46.47}{56.79} & \paired{58.27}{69.13} \\
    FEAT (2020) & \cnnbackbone & \paired{51.50}{53.90} & \paired{50.21}{50.10} & \paired{48.28}{56.86} & \paired{50.05}{57.53} \\
    ANIL (2020) & \cnnbackbone & \paired{70.16}{76.15} & \paired{80.26}{87.20} & \paired{53.23}{55.92} & \paired{59.79}{64.77} \\
    BOIL (2021) & \cnnbackbone & \paired{70.76}{81.48} & \paired{81.98}{\second{91.20}} & \paired{55.74}{60.29} & \paired{61.51}{67.83} \\
    Meta-Baseline (2021) & \cnnbackbone & \paired{74.81}{81.87} & \paired{84.04}{90.32} & \paired{56.44}{\second{61.88}} & \paired{61.57}{69.90} \\
    DeepBDC (2022) & \cnnbackbone & \paired{44.70}{55.37} & \paired{66.12}{77.94} & \paired{45.89}{54.83} & \paired{58.18}{64.17}\\
    \hline
    \multicolumn{6}{l}{\textit{ViT-FSL}} \\
    ViT-ProtoNet & \vitbackbone & 77.00 & 88.74 & 58.72 & 67.34 \\
    PMF (2022) & \vitbackbone & 78.40 & 88.20 & 58.81 & \best{70.24} \\
    MEM-FS (2023) & \vitbackbone & 63.79 & 78.73 & 37.17 & 58.55 \\
    DIPA (2024) & \vitbackbone & 66.90 & 84.01 & 52.90 & 65.50 \\
    ReCIT (2025) & \vitbackbone & 71.98 & 80.74 & 54.50 & 63.97 \\
    REAP (2025) & \vitbackbone & 77.68 & 89.51 & 57.47 & 67.75 \\
    \hline
  \end{tabular*}
\end{table}

\begin{table*}[t]
  \centering
  \caption{Five-way EOC accuracy (\%). Paired CNN entries show Conv64F above ResNet-12; ViTs use DINO-initialized ViT-S. Bold and underlined values mark the best and second-best results per column across all configurations. BandA/B denote X-to-Ku/Ku-to-X transfer.}
  \label{tab:eoc-main}
  \scriptsize
  \renewcommand{\arraystretch}{1.2}
  \setlength{\tabcolsep}{2pt}
  \begin{tabular*}{\textwidth}{@{\extracolsep{\fill}}llcccccccc@{}}
    \hline
    \multirow{2}{*}{Method} & \multirow{2}{*}{Backbone} & \multicolumn{2}{c}{EOC-Semantic} & \multicolumn{2}{c}{EOC-Sensor} & \multicolumn{2}{c}{EOC-BandA} & \multicolumn{2}{c}{EOC-BandB} \\
    \cline{3-4}\cline{5-6}\cline{7-8}\cline{9-10}
     &  & 1-shot & 5-shot & 1-shot & 5-shot & 1-shot & 5-shot & 1-shot & 5-shot \\
    \hline\hline
    \multicolumn{10}{l}{\textit{CNN-FSL}} \\
    ProtoNet (2017) & \cnnbackbone & \paired{36.64}{39.59} & \paired{49.52}{50.88} & \paired{55.71}{68.83} & \paired{78.16}{83.41} & \paired{38.89}{89.02} & \paired{56.25}{97.52} & \paired{34.92}{64.75} & \paired{47.66}{77.44} \\
    DN4 (2019) & \cnnbackbone & \paired{37.06}{38.14} & \paired{50.35}{51.60} & \paired{63.81}{64.44} & \paired{82.37}{85.29} & \paired{56.38}{\second{92.45}} & \paired{70.06}{97.60} & \paired{45.89}{64.77} & \paired{58.36}{\second{78.68}} \\
    CAN (2019) & \cnnbackbone & \paired{39.14}{39.80} & \paired{46.44}{48.52} & \paired{68.43}{69.53} & \paired{79.57}{82.91} & \paired{48.40}{\best{98.08}} & \paired{59.88}{\best{98.97}} & \paired{39.38}{\best{69.28}} & \paired{48.80}{\best{80.48}} \\
    RFS (2020) & \cnnbackbone & \paired{41.36}{\best{41.86}} & \paired{50.77}{\best{54.29}} & \paired{52.67}{70.01} & \paired{69.53}{84.56} & \paired{29.35}{67.67} & \paired{41.74}{87.39} & \paired{28.13}{48.17} & \paired{37.77}{67.86} \\
    FEAT (2020) & \cnnbackbone & \paired{36.61}{36.13} & \paired{40.89}{34.98} & \paired{43.05}{60.82} & \paired{46.11}{66.52} & \paired{28.43}{63.20} & \paired{33.85}{73.93} & \paired{29.17}{58.82} & \paired{30.97}{66.46} \\
    ANIL (2020) & \cnnbackbone & \paired{39.20}{38.26} & \paired{48.95}{46.39} & \paired{63.06}{72.38} & \paired{79.24}{81.88} & \paired{38.77}{79.60} & \paired{54.44}{94.17} & \paired{34.76}{60.33} & \paired{47.77}{74.72} \\
    BOIL (2021) & \cnnbackbone & \paired{40.70}{36.99} & \paired{49.03}{47.51} & \paired{65.54}{74.90} & \paired{79.73}{83.67} & \paired{38.47}{84.40} & \paired{52.49}{95.81} & \paired{34.57}{\second{64.84}} & \paired{45.95}{78.63} \\
    Meta-Baseline (2021) & \cnnbackbone & \paired{39.46}{37.69} & \paired{49.65}{49.43} & \paired{60.19}{67.67} & \paired{72.92}{82.65} & \paired{45.06}{92.43} & \paired{62.31}{97.84} & \paired{39.04}{63.61} & \paired{50.78}{76.98} \\
    DeepBDC (2022) & \cnnbackbone & \paired{35.31}{37.52} & \paired{44.08}{49.46} & \paired{34.37}{55.57} & \paired{60.78}{83.72} & \paired{28.40}{41.37} & \paired{39.63}{81.17} & \paired{27.24}{39.41} & \paired{36.08}{67.42} \\
    \hline
    \multicolumn{10}{l}{\textit{ViT-FSL}} \\
    ViT-ProtoNet & \vitbackbone & 41.54 & 50.49 & \second{78.42} & \best{92.90} & 43.47 & 98.16 & 38.15 & 72.13 \\
    PMF (2022) & \vitbackbone & 35.41 & 42.74 & \best{82.53} & \second{92.42} & 51.70 & \second{98.73} & 43.74 & 70.59 \\
    MEM-FS (2023) & \vitbackbone & 33.52 & 45.29 & 36.40 & 79.08 & 31.45 & 39.60 & 27.34 & 33.41 \\
    DIPA (2024) & \vitbackbone & \second{41.63} & \second{54.22} & 69.74 & 88.52 & 31.20 & 47.13 & 27.52 & 40.33 \\
    ReCIT (2025) & \vitbackbone & 39.37 & 53.82 & 58.20 & 73.35 & 42.92 & 50.03 & 28.53 & 37.01 \\
    REAP (2025) & \vitbackbone & 40.38 & 52.42 & 65.79 & 79.84 & 29.02 & 31.77 & 26.05 & 29.90 \\
    \hline
  \end{tabular*}
\end{table*}

\begin{table}[t]
  \centering
  \caption{Accuracy gains of ResNet-12 over Conv64F across six benchmark settings (pp). \textcolor{blue!65!black}{Blue}~\legendbox{gainpos} and \textcolor{red!70!black}{red}~\legendbox{gainneg}
    indicate positive and negative gains, respectively. Within each sign, darker shading indicates a larger absolute gain, while white indicates zero gain.}
  \label{tab:backbone-gains}

  \scriptsize
  \renewcommand{\arraystretch}{1.15}
  \setlength{\tabcolsep}{2pt}
  \setlength{\arrayrulewidth}{0.4pt}
  \arrayrulecolor{white}

  \begin{tabular*}{\columnwidth}
    {@{\extracolsep{\fill}}l|c|c|c|c|c|c@{}}
    \multicolumn{7}{c}{\textbf{(a) 1-shot}} \\
    \hline
    \rowcolor{gainheader}
    \textbf{Method}
    & \textbf{Std} & \textbf{Hard}
    & \textbf{Sem.} & \textbf{Sens.}
    & \textbf{BandA} & \textbf{BandB} \\
    \hline

    ProtoNet
    & \gain{16.1} & \gain{5.4} & \gain{3.0}
    & \gain{13.1} & \gain{50.1} & \gain{29.8} \\ \hline
    DN4
    & \gain{12.2} & \gain{4.6} & \gain{1.1}
    & \gain{0.6} & \gain{36.1} & \gain{18.9} \\ \hline
    CAN
    & \gain{13.0} & \gain{6.1} & \gain{0.7}
    & \gain{1.1} & \gain{49.7} & \gain{29.9} \\ \hline
    RFS
    & \gain{17.0} & \gain{10.3} & \gain{0.5}
    & \gain{17.3} & \gain{38.3} & \gain{20.0} \\ \hline
    FEAT
    & \gain{2.4} & \gain{8.6} & \gain{-0.5}
    & \gain{17.8} & \gain{34.8} & \gain{29.7} \\ \hline
    ANIL
    & \gain{6.0} & \gain{2.7} & \gain{-0.9}
    & \gain{9.3} & \gain{40.8} & \gain{25.6} \\ \hline
    BOIL
    & \gain{10.7} & \gain{4.6} & \gain{-3.7}
    & \gain{9.4} & \gain{45.9} & \gain{30.3} \\ \hline
    Meta-Baseline
    & \gain{7.1} & \gain{5.4} & \gain{-1.8}
    & \gain{7.5} & \gain{47.4} & \gain{24.6} \\ \hline
    DeepBDC
    & \gain{10.7} & \gain{8.9} & \gain{2.2}
    & \gain{21.2} & \gain{13.0} & \gain{12.2} \\ \hline

    \multicolumn{7}{c}{} \\[-3pt]
    \multicolumn{7}{c}{\textbf{(b) 5-shot}} \\
    \hline
    \rowcolor{gainheader}
    \textbf{Method}
    & \textbf{Std} & \textbf{Hard}
    & \textbf{Sem.} & \textbf{Sens.}
    & \textbf{BandA} & \textbf{BandB} \\
    \hline

    ProtoNet
    & \gain{-0.3} & \gain{7.5} & \gain{1.4}
    & \gain{5.3} & \gain{41.3} & \gain{29.8} \\ \hline
    DN4
    & \gain{8.6} & \gain{5.8} & \gain{1.3}
    & \gain{2.9} & \gain{27.5} & \gain{20.3} \\ \hline
    CAN
    & \gain{9.4} & \gain{7.8} & \gain{2.1}
    & \gain{3.3} & \gain{39.1} & \gain{31.7} \\ \hline
    RFS
    & \gain{13.5} & \gain{10.9} & \gain{3.5}
    & \gain{15.0} & \gain{45.7} & \gain{30.1} \\ \hline
    FEAT
    & \gain{-0.1} & \gain{7.5} & \gain{-5.9}
    & \gain{20.4} & \gain{40.1} & \gain{35.5} \\ \hline
    ANIL
    & \gain{6.9} & \gain{5.0} & \gain{-2.6}
    & \gain{2.6} & \gain{39.7} & \gain{27.0} \\ \hline
    BOIL
    & \gain{9.2} & \gain{6.3} & \gain{-1.5}
    & \gain{3.9} & \gain{43.3} & \gain{32.7} \\ \hline
    Meta-Baseline
    & \gain{6.3} & \gain{8.3} & \gain{-0.2}
    & \gain{9.7} & \gain{35.5} & \gain{26.2} \\ \hline
    DeepBDC
    & \gain{11.8} & \gain{6.0} & \gain{5.4}
    & \gain{22.9} & \gain{41.5} & \gain{31.3} \\ \hline
  \end{tabular*}
\end{table}

% CLIP methods classify over all target classes in each setting.
\begin{table*}[t]
  \centering
  \caption{All-class CLIP adaptation accuracy (\%) with one or five support images per class. Settings contain 20, 23, 9, 10, 40, and 40 target classes, respectively; results are not directly comparable with five-way CNN/ViT accuracy. Bold and underlined values mark the best and second-best results per column across all configurations.}
  \label{tab:clip-all-novel}
  \scriptsize
  \renewcommand{\arraystretch}{1.2}
  \setlength{\tabcolsep}{2pt}
  \arrayrulecolor{black}
  \setlength{\arrayrulewidth}{0.5pt}
  \begin{tabular*}{\textwidth}{@{\extracolsep{\fill}}ll*{12}{c}@{}}
    \hline
    \multirow{2}{*}{Method} & \multirow{2}{*}{Backbone} & \multicolumn{2}{c}{SOC-Standard} & \multicolumn{2}{c}{SOC-Hard} & \multicolumn{2}{c}{EOC-Semantic} & \multicolumn{2}{c}{EOC-Sensor} & \multicolumn{2}{c}{EOC-BandA} & \multicolumn{2}{c}{EOC-BandB} \\
    \cline{3-4}\cline{5-6}\cline{7-8}\cline{9-10}\cline{11-12}\cline{13-14}
     & & 1-shot & 5-shot & 1-shot & 5-shot & 1-shot & 5-shot & 1-shot & 5-shot & 1-shot & 5-shot & 1-shot & 5-shot \\
    \hline\hline
    CoOp (2022) & CLIP-ViT-B/16 & 28.93 & 46.95 & 11.05 & 21.57 & 13.36 & 12.04 & 41.48 & 69.23 & 2.99 & 2.44 & 3.73 & 3.27 \\
    Tip-Adapter (2022) & CLIP-ViT-B/16 & 31.23 & 38.30 & 11.15 & 15.43 & \best{23.35} & 14.22 & 36.08 & 48.90 & 2.93 & 3.72 & \second{4.25} & 3.53 \\
    ProKeR (2025) & CLIP-ViT-B/16 & \best{49.62} & \best{61.85} & \best{24.85} & \best{34.69} & 18.58 & \best{23.40} & \second{58.70} & \second{81.04} & \second{4.65} & \best{9.37} & 4.03 & \best{7.26} \\
    2SFS (2025) & CLIP-ViT-B/16 & 38.56 & 50.16 & 19.06 & 30.75 & 15.62 & 19.13 & 50.74 & 74.58 & 3.19 & 5.93 & 2.85 & 4.31 \\
    TOGA (2026) & CLIP-ViT-B/16 & 42.41 & 57.06 & 20.07 & \second{33.85} & 12.56 & \second{21.24} & 48.78 & 75.65 & 4.30 & \second{8.87} & 3.49 & \second{6.50} \\
    SD-LoRA (2026) & CLIP-ViT-B/16 & \second{45.24} & 58.21 & 20.50 & 24.81 & 17.06 & 13.02 & 47.38 & 70.18 & \best{5.40} & 4.44 & \best{4.67} & 4.03 \\
    Few-shot-CLIP-SGD (2026) & CLIP-ViT-B/16 & 43.46 & \second{61.32} & \second{24.66} & 30.01 & \second{22.96} & 17.24 & \best{60.64} & \best{83.99} & 3.62 & 7.66 & 3.73 & 3.21 \\
    \hline
  \end{tabular*}
\end{table*}

\begin{table}[t]
  \centering
  \caption{Marginal contribution of class text on OmniSAR (percentage points). \textcolor{blue!65!black}{Blue} and \textcolor{red!70!black}{red} values indicate positive and negative gains, respectively.}
  \label{tab:clip-text-gain}
  \scriptsize
  \renewcommand{\arraystretch}{1.2}
  \setlength{\tabcolsep}{2pt}
  \arrayrulecolor{black}
  \setlength{\arrayrulewidth}{0.5pt}

  \begin{tabular*}{\columnwidth}
    {@{\extracolsep{\fill}}lcccc@{}}
    \hline
    \multirow{2}{*}{Setting}
      & \multicolumn{2}{c}{Tip-Adapter}
      & \multicolumn{2}{c}{ProKeR} \\
    \cline{2-3}\cline{4-5}
      & 1-shot & 5-shot & 1-shot & 5-shot \\
    \hline\hline
    SOC-Standard
      & \textgain{-14.30}{0.98}
      & \textgain{-1.37}{0.68}
      & \textgain{+0.54}{0.61}
      & \textgain{-0.75}{0.31} \\
    SOC-Hard
      & \textgain{-3.33}{0.73}
      & \textgain{-1.06}{0.62}
      & \textgain{-0.38}{0.39}
      & \textgain{-0.86}{0.32} \\
    EOC-Semantic
      & \textgain{-10.01}{1.91}
      & \textgain{-4.36}{1.37}
      & \textgain{-1.51}{0.82}
      & \textgain{-1.84}{0.66} \\
    EOC-Sensor
      & \textgain{-18.92}{1.89}
      & \textgain{-3.45}{0.82}
      & \textgain{-2.01}{0.95}
      & \textgain{-1.19}{0.55} \\
    EOC-BandA
      & \textgain{-1.56}{0.19}
      & \textgain{-1.44}{0.27}
      & \textgain{-0.81}{0.17}
      & \textgain{-2.26}{0.17} \\
    EOC-BandB
      & \textgain{-1.15}{0.14}
      & \textgain{-1.15}{0.19}
      & \textgain{-0.83}{0.12}
      & \textgain{-1.94}{0.21} \\
    \hline
  \end{tabular*}

  \par\vspace{2pt}
  \parbox{\columnwidth}{%
    \scriptsize
    $\Delta=\mathrm{Acc}_{\mathrm{visual+text}}
    -\mathrm{Acc}_{\mathrm{visual}}$.
    Values are means $\pm$ paired 95\% confidence intervals
    over 50 support/validation draws. Each class provides $K$ support labels and four additional validation labels; validation images are excluded from queries.
    All target classes are retained.
  }
\end{table}

\section{Results and Discussion}
\label{sec:results}
\begin{figure}[t!]
\centering
\includegraphics[width=\columnwidth]{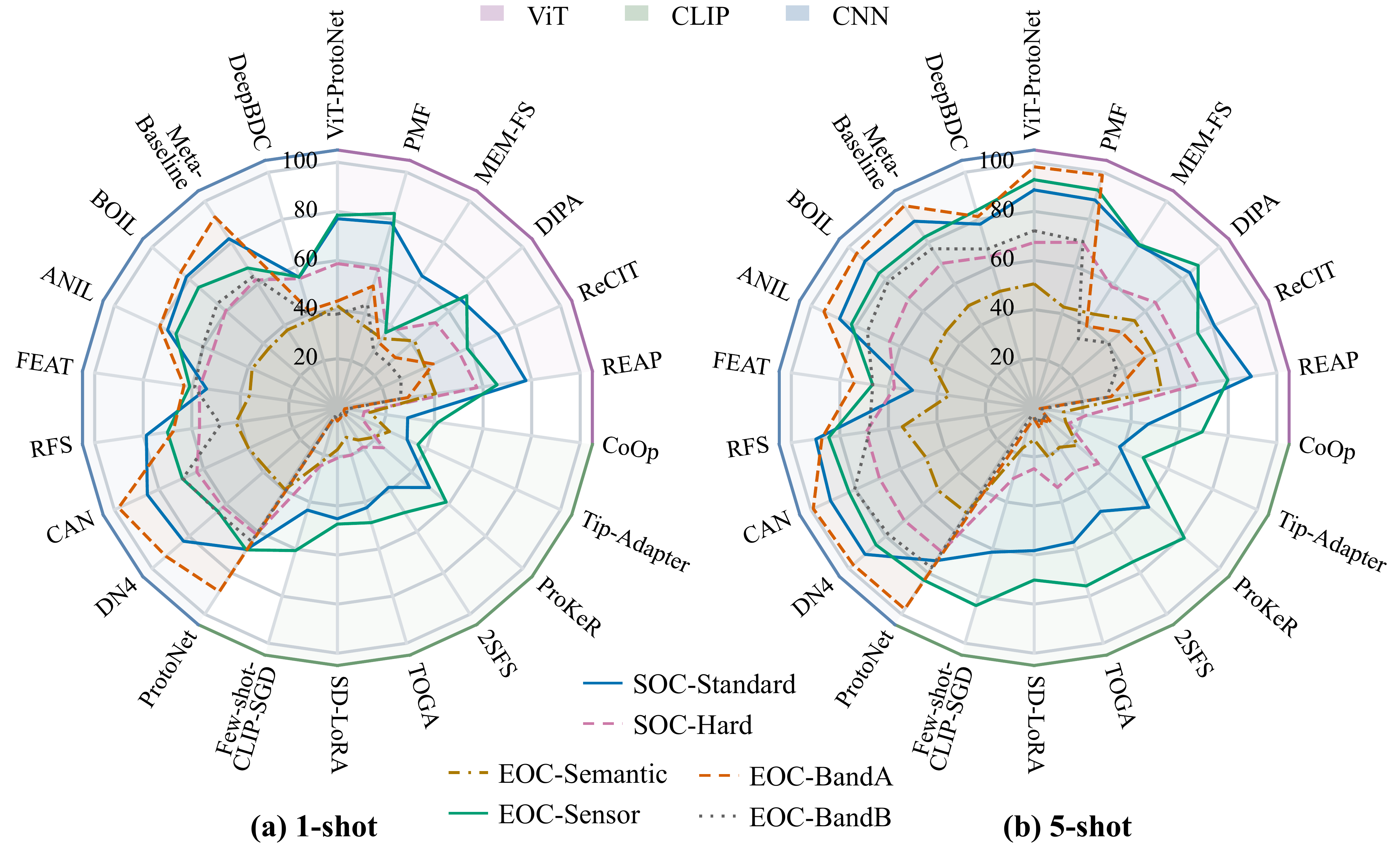}
\caption{Accuracy profiles for (a) one shot and (b) five shots. Axes represent methods grouped into ViT, CLIP, and CNN families; colored curves represent the six settings. CNN results use ResNet-12. CNN/ViT evaluation is five-way, whereas CLIP retains all target classes.}
\label{fig:result-radar}
\end{figure}

Performance on OmniSAR is shaped by both the transfer setting and the available support, as shown in Tables~\ref{tab:soc-main}--\ref{tab:clip-all-novel}. Fig.~\ref{fig:result-radar} provides an intuitive illustration of the performance of representative methods in each setting. Among the five-way CNN/ViT configurations, SAR-trained CNNs achieve strong standard and cross-band recognition, while pretrained ViTs are particularly effective under sensor shifts. Method rankings vary across semantic and acquisition shifts. CLIP adaptation is analyzed within its all-class protocol, and a paired ablation is used to identify the contribution of class text.

% Overall performance profiles and support-size effects.

% Overall performance profiles and support-size effects.
\begin{figure}[t!]
\centering
\includegraphics[width=\columnwidth,keepaspectratio]{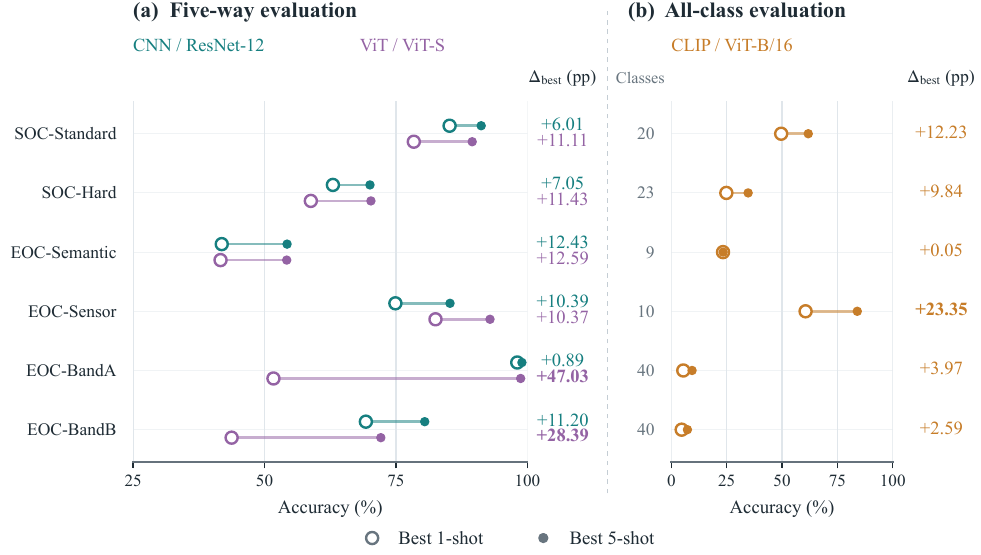}
\caption{Best one-shot and five-shot accuracies across the six OmniSAR settings. (a) Five-way evaluation of CNN and ViT methods using ResNet-12 and ViT-S, respectively. (b) All-class evaluation of CLIP ViT-B/16 methods, with target-class counts shown. Open and filled circles denote independently selected one-shot and five-shot maxima within each track and setting. $\Delta_{\mathrm{best}}$ indicates their difference in percentage points; the two maxima may correspond to different methods.}
\label{fig:result_analysis}
\end{figure}

% Trained ProtoNet features and paired classification margins.
\begin{figure}[t!]
\centering
\includegraphics[width=\columnwidth,keepaspectratio]{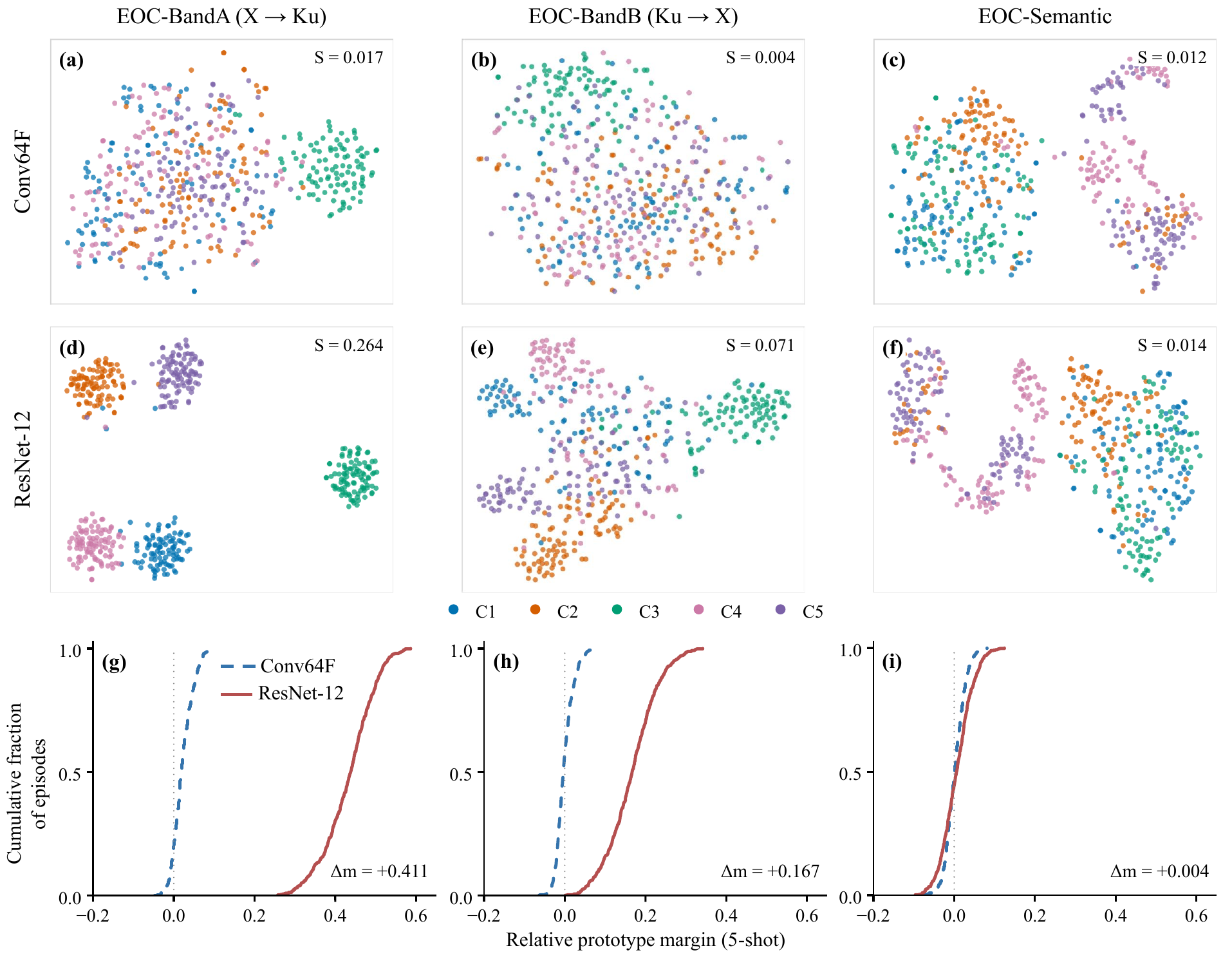}
\caption{Trained ProtoNet features and classification margins. (a)--(f) Independent t-SNE projections for Conv64F and ResNet-12 using matched test samples; $S$ is the silhouette score in the original feature space. (g)--(i) Cumulative distributions of episode-mean relative prototype margins over 600 paired five-way five-shot tasks. Larger margins indicate stronger separation from the nearest competing prototype; $\Delta m$ denotes the mean backbone difference.}
\label{fig:feature_analysis}
\end{figure}

\subsection{Novel-Category Recognition and Sensor Adaptation}
SAR-trained CNNs achieve strong novel-category recognition: CAN/ResNet-12 leads SOC-Standard at both support sizes, while DN4 and BOIL reach comparable five-shot performance. DN4 and CAN use local descriptor matching and support--query cross-attention, respectively~\cite{li2019dn4,hou2019can}. With Conv64F, Meta-Baseline performs best, showing that method rankings vary with the backbone. On SOC-Hard, PMF leads at five shots, closely followed by DN4/ResNet-12 and Meta-Baseline/ResNet-12. Competitive results are thus obtained by methods with different training and adaptation strategies.

On EOC-Sensor, PMF leads at one shot and ViT-ProtoNet at five shots. Both use DINO-initialized ViT-S, with different adaptation procedures. Their results establish strong baselines for recognition with labeled target-sensor support. Within the CNN track, all methods perform better with ResNet-12 than with Conv64F, and BOIL consistently exceeds ANIL with ResNet-12.

\subsection{Setting-Dependent CNN Backbone Gains}
The largest and most consistent CNN backbone gains are obtained in cross-band recognition. ResNet-12 improves all nine methods over Conv64F in both band directions and at both support sizes (Table~\ref{tab:backbone-gains}), with CAN achieving the strongest results. The backbone advantage recurs across different learning strategies. In EOC-Semantic, backbone differences are small, and four methods show decreases at each support size; RFS/ResNet-12 and DIPA provide the strongest CNN and ViT results, respectively. This setting dependence shows that effective acquisition-domain adaptation does not necessarily imply equally strong transfer across target semantics.

The trained ProtoNet features in Fig.~\ref{fig:feature_analysis} show clearer class separation with ResNet-12 on BandA and BandB. Higher silhouette scores are also obtained in the original feature space for the displayed classes. In EOC-Semantic, however, the class distributions still overlap substantially with both backbones. Paired prototype margins extend this comparison to all eligible target categories: replacing Conv64F with ResNet-12 increases the mean margin by 0.411 on BandA and 0.167 on BandB, compared with only 0.004 on EOC-Semantic. These observations agree with the accuracy results, indicating improved class discrimination in the cross-band settings but little benefit in cross-semantic transfer. The differences reflect the complete backbone configurations and cannot be attributed separately to residual structure, capacity, or pooling.

All nine methods using ResNet-12 achieve higher accuracy on BandA (X-to-Ku) than on BandB (Ku-to-X). The same 40 vehicle categories are used in both directions, and per-class target quotas are matched. However, the source training sets differ in size. The observed X-to-Ku advantage therefore holds under the adopted partitions and cannot be attributed to radar-band direction alone.

% Paired Tip-Adapter predictions with and without class text.
\begin{figure}[t!]
\centering
\includegraphics[width=\columnwidth,keepaspectratio]{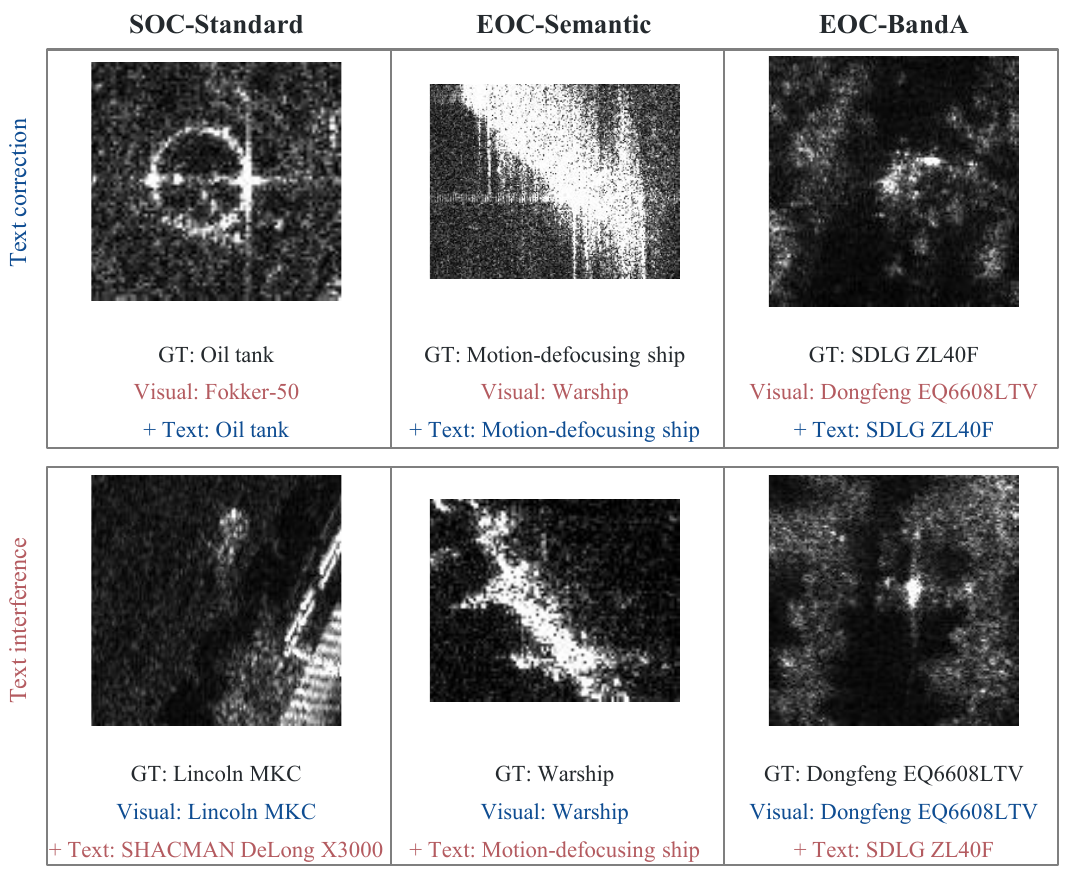}
\caption{Effect of class text on five-shot Tip-Adapter predictions with frozen CLIP ViT-B/16. Columns show SOC-Standard, EOC-Semantic, and EOC-BandA. The top row shows text corrections; the bottom row shows text interference. \textcolor{blue!65!black}{Blue}/\textcolor{red!65!black}{red} labels indicate \textcolor{blue!65!black}{correct}/\textcolor{red!70!black}{incorrect} predictions; GT denotes ground truth.}
\label{fig:clip-text-examples}
\end{figure}

\subsection{Support-Size Effects in Pretrained ViTs}
All six pretrained ViT methods improve from one to five shots in every setting. The largest increase occurs on BandA (Fig.~\ref{fig:result_analysis}), where the accuracy of ViT-ProtoNet increases from 43.47\% to 98.16\%, with a similarly strong gain for PMF. Their five-shot performance approaches the leading CNN result, indicating that additional target support can substantially reduce the one-shot gap. For prototype-based recognition, the additional support images are used to estimate class means; PMF also includes adaptation stages~\cite{hu2022pushing}.

Method-dependent gains remain evident under the shared ViT-S/DINO configuration. DIPA, ReCIT, and REAP improve with five shots, but their cross-band accuracy remains below that of ViT-ProtoNet and PMF. Improvements are also observed on EOC-Sensor and EOC-Semantic. The differing gains characterize the evaluated methods and their sensitivity to support size under a common initialization.

\subsection{Vision--Language Adaptation and Text Contribution}
As shown in Table~\ref{tab:clip-all-novel}, ProKeR achieves the highest accuracy on both SOC settings, while Few-shot-CLIP-SGD performs best on EOC-Sensor. The contribution of class-name text is examined through the paired ablation in Table~\ref{tab:clip-text-gain}. Removing text improves the mean accuracy of Tip-Adapter in every evaluated configuration. The same trend is observed for ProKeR, except on one-shot SOC-Standard, where the small gain from text has a confidence interval that includes zero. Overall, 22 of the 24 paired confidence intervals fall below zero. Class-name text therefore provides no consistent benefit under the evaluated prompts and selected hyperparameters. This result concerns the text used during adaptation: both variants retain the same CLIP visual encoder pretrained with image--text supervision~\cite{radford2021clip}.

Examples of both text corrections and text-induced errors are shown in Fig.~\ref{fig:clip-text-examples}. Adding text corrects selected predictions for an oil tank, a ship affected by motion defocusing, and a vehicle model. However, some correctly classified ship and vehicle samples are assigned incorrect labels after text is added. One possible explanation is that class-name text does not adequately describe the appearance of these targets in SAR images. Color cues are absent from grayscale SAR chips, and target appearance depends on scattering structure, viewpoint, and acquisition conditions~\cite{moreira2013tutorial,chen2016deepatr}. These observations motivate further investigation of when textual information should be used and how it can be better aligned with SAR imagery, drawing on SAR-specific image--text resources~\cite{he2025sartext,ma2025sarvlm,sarclip2025}.

\section{Conclusion}
\label{sec:conclusion}
In this paper, we introduced OmniSAR, a unified dataset and benchmark for few-shot SAR image classification. It brings together 287,190 images from 13 SAR sources, covering 103 fine-grained categories across multiple sensors and radar bands. Six evaluation settings were established to assess recognition of unseen categories and adaptation to new acquisition conditions, and 22 representative methods were evaluated. The baselines characterize setting-dependent backbone gains, support-size effects in pretrained ViTs, and the interaction between class text and visual evidence. We hope that OmniSAR will support the development and systematic evaluation of few-shot SAR classification methods.

\ifCLASSOPTIONcaptionsoff
  \newpage
\fi

\bibliographystyle{IEEEtran}

\bibliography{IEEEabrv,refs}

\end{document}